\PassOptionsToPackage{table,xcdraw,dvipsnames}{xcolor}
\documentclass[letterpaper]{article} %
\usepackage{aaai2027}  %
\usepackage{times}  %
\usepackage{helvet}  %
\usepackage{courier}  %
\usepackage[hyphens]{url}  %
\usepackage{graphicx} %
\usepackage{natbib}  %
\usepackage{caption} %
\usepackage{amsthm}

\newtheorem{theorem}{Theorem}
\usepackage{xcolor}

\usepackage{algorithm}
\usepackage{algorithmic}

\usepackage{newfloat}
\usepackage{listings}
\DeclareCaptionStyle{ruled}{labelfont=normalfont,labelsep=colon,strut=off} %
\floatstyle{ruled}
\newfloat{listing}{tb}{lst}{}
\floatname{listing}{Listing}
\usepackage{float} %
\usepackage{multicol}

\usepackage{booktabs}       %
\usepackage{amsfonts}       %
\usepackage{nicefrac}       %
\usepackage{microtype}      %
\usepackage{subcaption}

\usepackage{makecell}
\usepackage{bm}
\usepackage{amsmath}
\usepackage{amssymb}
\usepackage{cleveref}
\usepackage{multirow}
\usepackage{enumitem}
\usepackage{bbding}
\usepackage{diagbox}
\usepackage{xspace}
\usepackage{etoolbox}
\makeatletter
\AfterEndEnvironment{algorithm}{\let\@algcomment\relax}
\AtEndEnvironment{algorithm}{\kern2pt\hrule\relax\vskip3pt\@algcomment}
\let\@algcomment\relax
\newcommand\algcomment[1]{\def\@algcomment{\footnotesize#1}}
\renewcommand\fs@ruled{\def\@fs@cfont{\bfseries}\let\@fs@capt\floatc@ruled
  \def\@fs@pre{\hrule height.8pt depth0pt \kern2pt}%
  \def\@fs@post{}%
  \def\@fs@mid{\kern2pt\hrule\kern2pt}%
  \let\@fs@iftopcapt\iftrue}
\makeatother

\definecolor{hidden-red}{RGB}{205, 44, 36}
\definecolor{hidden-blue}{RGB}{194,232,247}
\definecolor{hidden-orange}{RGB}{243,202,120}
\definecolor{hidden-green}{RGB}{34,139,34}
\definecolor{hidden-pink}{RGB}{255,245,247}
\definecolor{hidden-black}{RGB}{20,68,106}
\definecolor{highlight}{RGB}{210, 235, 215}
\definecolor{class}{RGB}{245,245,245}

\newcommand{\modelname}{REBIND\xspace}
\newcommand{\unbind}{\Phi}
\newcommand{\rebind}{\Phi^{-1}}
\newcommand{\std}[1]{{\tiny#1}}

\title{Unbind, Edit, Then Rebind: \\On Adaptive Editing for Composed Image Retrieval}
\author {
    Xuhang Lou\textsuperscript{\rm 1,\rm 2,\rm 3},
    Jun Li\textsuperscript{\rm 1,2},
    Haomiao Tang\textsuperscript{\rm 4},
    Shu-Tao Xia\textsuperscript{\rm 1,2},
    Jinpeng Wang\textsuperscript{\rm 3}\thanks{Corresponding author.}
}
\affiliations {
    \textsuperscript{\rm 1}Tsinghua Shenzhen International Graduate School, Tsinghua University\\
    \textsuperscript{\rm 2}Peng Cheng Laboratory\\
    \textsuperscript{\rm 3}Harbin Institute of Technology, Shenzhen\\
    \textsuperscript{\rm 4}Tencent Inc. \\
    2023311102@stu.hit.edu.cn, wangjp26@gmail.com
}

\begin{document}

\maketitle
\begin{abstract}
Composed Image Retrieval aims to retrieve the target image given a reference image and a textual modification.
Existing methods either overlook fine-grained editing on image components or rely on direct alignment in the fine-grained level without holistic semantics.
To address this issue, we propose \modelname{}, an Unbind-Edit-Rebind pipeline that unbinds components from the holistic visual space, edits them according to the fine-grained modification, and rebinds them back for retrieval.
Specifically, we first map the holistic image representations into fine-grained components through a network parameterized with the Cayley transform. 
The model then learns to distinguish preserved and active components according to the modification text via Partial Optimal Transport and performs adaptive editing.
Finally, the edited components are rebound to holistic semantics for retrieval.
Extensive experiments on Fashion-IQ and CIRR demonstrate that \modelname{} achieves state-of-the-art performance.  
\end{abstract}

\begin{links}
    \link{Code}{https://github.com/9rz9rz/AAAI27-REBIND}
\end{links}
\section{Introduction}
\label{sec:intro}
\begin{figure}[t]
    \centering
    \includegraphics[width=\linewidth]{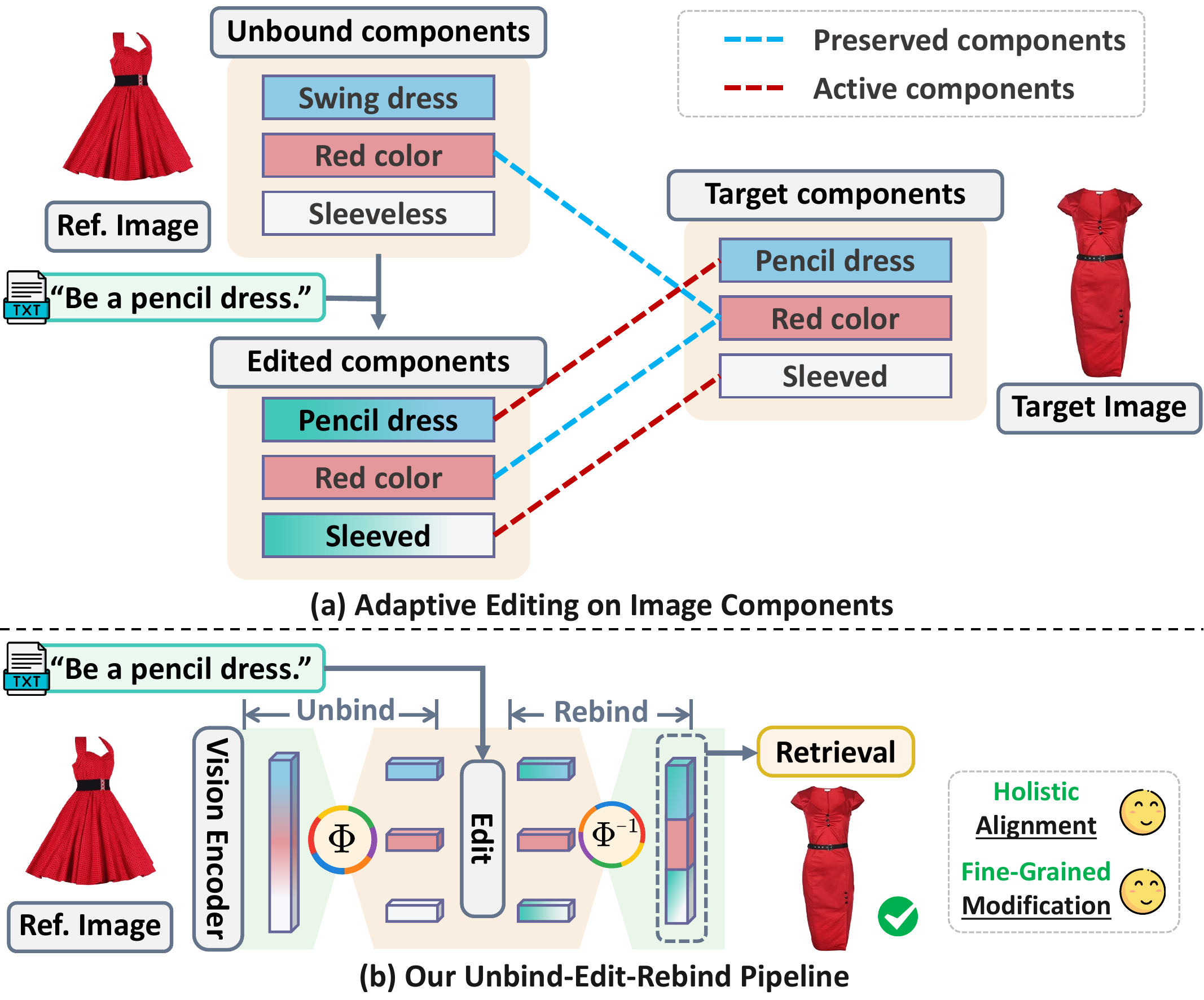} 
    \caption{
    (a) We model the CIR editing process with preserved components shared by the reference and target, and active components edited according to the modification text.
    (b) \modelname{} unbinds components, edits them in the fine-grained space, and rebinds them to the holistic space, achieving adaptive modifications while maintaining holistic alignment.
    }
    \label{fig:teaser}
\end{figure}
Composed Image Retrieval (CIR) \cite{vo2019composing} aims at retrieving the target image given a reference image and a modification text, and has broad applications in e-commerce and interactive retrieval. 
Intuitively, the modification is performed at the fine-grained level and targets certain components of the image. 
However, \textit{the whole is more than the sum of its parts}. Images with similar sets of components do not necessarily align semantically; thus aligning the components directly would be suboptimal.
This poses the core challenge: How to coordinate the \textit{fine-grained level} components for modification, and the \textit{holistic level} semantics for retrieval?

Existing CIR methods typically fall into a dilemma between holistic and fine-grained editing and alignment.
Holistic methods \cite{hug, cope, vo2019composing} operate entirely in the visual space, fusing the reference image and text into a single representation. While maintaining global context, this paradigm provides limited control over fine-grained attributes. Conversely, attribute-level methods \cite{ccin, cotmr, hit} decompose the reference into multiple attributes, edit them, and align the result with symmetrically decomposed target attributes via mean pooling \cite{encoder} or one-to-one matching \cite{ccin, cotmr}. However, attribute-level similarity does not guarantee holistic semantic alignment. Furthermore, performing retrieval in the attribute space introduces additional computational overhead, as it requires storing multiple attributes per candidate and computing attribute similarities.

To break this dilemma, we argue that CIR models should go beyond focusing exclusively on either holistic or fine-grained alignment, and explore a synergistic paradigm: performing editing on components while ensuring holistic visual alignment. 
Guided by this insight, we propose \modelname{}, an \emph{Unbind--Edit--Rebind} pipeline. 
As illustrated in \cref{fig:teaser}(b), the original holistic visual representations are first mapped to components for fine-grained editing, then mapped back to the visual space for retrieval with holistic semantics.

Holistic representations inherently entangle semantics, making precise local editing difficult. We introduce the \textbf{Invertible Component Mapper (ICM)} parameterized with the Cayley transform \cite{cayley}, which establishes a strictly bijective network for unbind-rebind operations.
However, the input modification text usually does not specify how \textit{each} component changes. Therefore, the model must infer component-wise modifications by comparing the given reference and target.
As shown in \cref{fig:teaser}(a), our \textbf{Adaptive Component Editor (ACE)} formulates the component-level correspondence between the two images as a Partial Optimal Transport (POT) \cite{pot} problem, providing a data-driven signal to distinguish \textit{active} components (which require modification) and \textit{preserved} components (which should remain unchanged).
Instead of enforcing manually designed, fixed rules on components, \modelname{} dynamically learns fine-grained editing given a modification text.
Besides, considering that preserved components already exist in the reference image, they should remain consistent after applying the modification. We therefore introduce a \textbf{Semantic Consistency Loss (SCL)}, which constrains the consistency of preserved components in the holistic visual space after rebinding.

Extensive comparisons on Fashion-IQ \cite{fashioniq} and CIRR \cite{cirr} demonstrate that \modelname{} achieves state-of-the-art performance.
It coordinates fine-grained component-level editing with holistic visual space retrieval, enabling precise modifications while maintaining global semantic consistency.
Ablation studies and visualizations confirm that \modelname{} accurately distinguishes between preserved and active components, and performs precise component-level editing.

Our contributions are summarized as follows:
\begin{enumerate}
    \item We propose an \emph{Unbind--Edit--Rebind} pipeline for CIR, which enables fine-grained component editing while preserving holistic visual semantics for effective retrieval.
    \item Our \modelname{} performs transformations between the holistic visual level and the fine-grained level with a bijective mapping, guides the adaptive editing process with Partial Optimal Transport for precise editing.
    \item Extensive experiments validate  \modelname{}'s effectiveness. Detailed ablation studies further show it distinguishes components precisely and performs fine-grained editing on them for retrieval.
\end{enumerate}
\section{Related Work}
\label{sec:relatedwork}

\subsection{Composed Image Retrieval}
Prior works leverage pretrained Vision-Language Models (VLMs) to fuse the reference image and modification text into a unified query, particularly in zero-shot settings
\cite{pic2word, isearle}.
CoPE \cite{cope}, HUG \cite{hug}, and RUNC \cite{runc} further model the inherent uncertainty of the composed query as a whole, while CIG \cite{cig} and IP-CIR \cite{ipcir} build an image proxy as a holistic description of the target. Several works have also explored noisy correspondence in CIR \cite{tme, conesep, airknow, intent, habit}. 
However, these holistic-level approaches operate solely in the visual space by fusing the composed query into a single representation, providing limited control over fine-grained attributes.

Another line of research models CIR at the fine-grained level. LLM-based approaches \cite{ccin, cotmr, mcotmvs} instruct a Large Language Model to identify semantic components. 
Orthogonal decomposition methods \cite{tgcir, tmm26cir} explicitly disentangle image representations into attributes and align them with the query. FDCA \cite{finecvr} explores attribute learning in a similar composed retrieval task.
Methods that extract attributes from natural language or pseudo-word representations \cite{hit, contextcir} summarize semantic components from textual cues.
While effective, alignment solely within the decomposed space may fail when images share similar attributes but differ holistically.

\begin{figure*}[th]
    \centering
    \includegraphics[width=\linewidth]{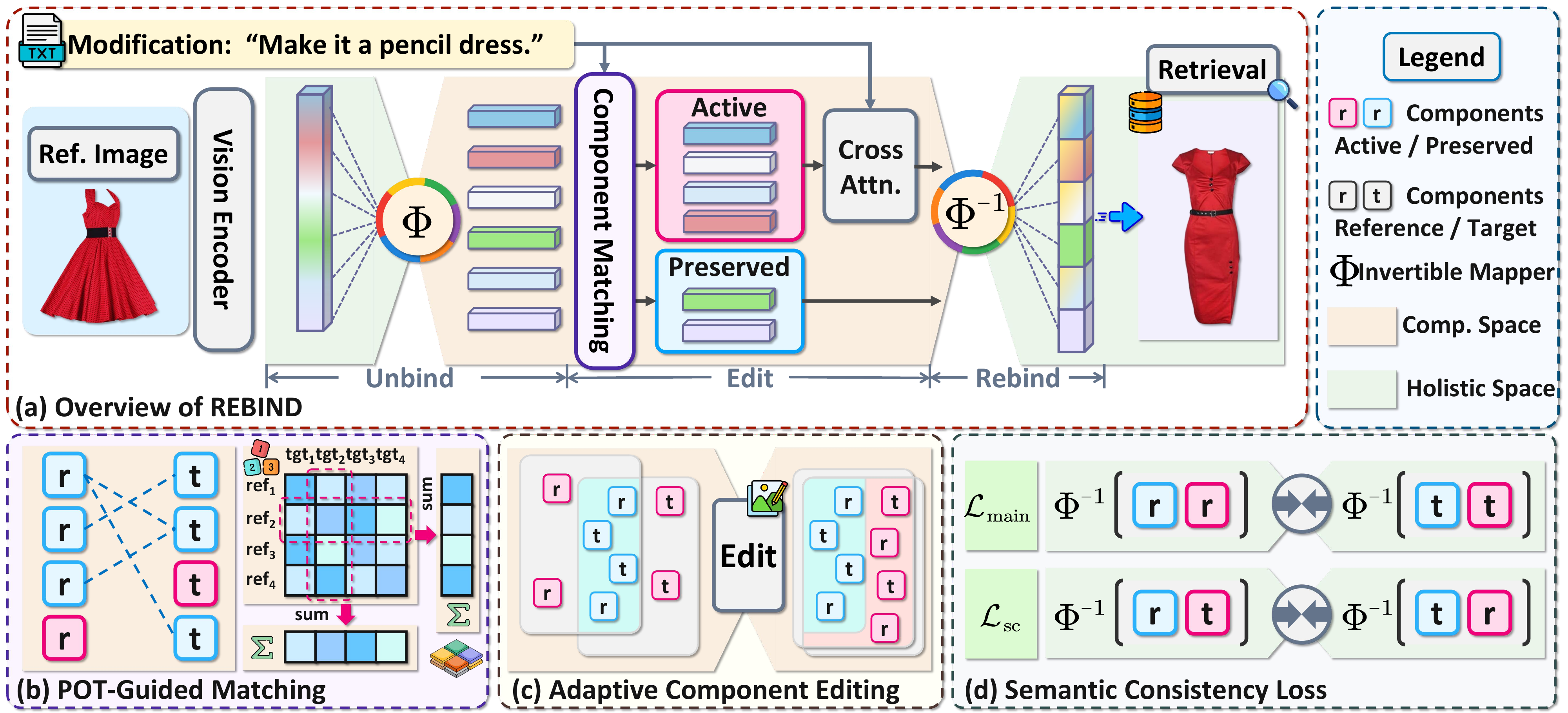}
    \caption{
    Overview of our method. 
    (a) Our proposed \modelname{} adopts an Unbind-Edit-Rebind pipeline, which enables fine-grained editing while performing retrieval in the holistic visual space. 
    (b) We apply Partial Optimal Transport to identify preserved components between a reference-target image pair. This allows the model to distinguish components based on image cues, facilitating adaptive editing.
    (c) Components are divided into \textit{preserved} ones and \textit{active} ones, where the former are kept and the latter are modified. Preserved components are aligned between reference and target before modification and are enforced to remain consistent after editing. The modification is conducted on active components of the reference, enforcing them to match the target components.
    (d) We introduce a Semantic Consistency Loss to ensure that preserved components remain consistent.
    }
    \label{fig:pipeline}
\end{figure*}
\subsection{Fine-Grained Representation Learning}
The idea of extracting fine-grained attributes from the holistic representations has been widely adopted in Fashion Retrieval \cite{superfashion}, Motion Generation \cite{wang2026generating}, and
Fine-Grained Image Retrieval \cite{queryopt}.
Some works aim to extract attributes with clear semantic meanings.
Typical methods include using textual inversion \cite{apattack},
natural language supervision \cite{zhou2024retrieval},
learnable prompts \cite{attriprompt}, 
and utilizing hyperbolic learning to model the inherent hierarchy of attributes \cite{hlformer}.
Another branch of work extracts representations with specific functional roles \cite{dreamprvr, holmes}, such as modality-shared or modality-specific representations, from multimodal or multi-view
\cite{autossvh} inputs.
Strategies include leveraging information theory  
\cite{zhou2023solution}, causal learning \cite{liu2026plug},
and frequency-driven methods \cite{li2025fd2}.
IIN \cite{iin} leverages the Invertible Neural Network (INN) to explore interpretability of hidden features. I2CD \cite{i2cd} further explores its application in Compositional Zero-Shot Learning. While effective, INNs require extra supervision. In this work, we utilize the Cayley transform to obtain components for editing.
\section{Method}
\label{sec:method}

\subsection{Problem Formulation and Overview}

Given a reference image $I_r$, a modification text $T_m$, and a candidate image set $\mathcal{C}$, Composed Image Retrieval (CIR) aims to retrieve the target image $I_t \in \mathcal{C}$ that satisfies the user intent specified by $(I_r,T_m)$.
We extract visual and textual features from a training triplet $(I_r, T_m, I_t)$. Specifically, 
\begin{equation}
X_r = E_v(I_r), X_t = E_v(I_t), F_m = E_t(T_m),
\end{equation}
where $X_r$, $X_t$ and $F_m$ are features for the reference, target, and modification text, respectively. 

Both $X_r$ and $X_t$ lie in the holistic visual space and are unsuitable for fine-grained modification. To address this, \modelname{} employs an Unbind--Edit--Rebind pipeline. As illustrated in \cref{fig:pipeline} (a), it first disentangles the holistic features into latent components $Z_r$, then edits them selectively using $F_m$ to produce the modified components $\hat{Z}_q$, and finally reorganizes them into a holistic representation $\hat{X}_q$ for retrieval. Formally,
\begin{equation}
X_r \xrightarrow[\text{Unbind }]{\unbind} Z_r 
   \xrightarrow{\text{Edit with } F_m} \hat{Z}_q 
   \xrightarrow[\text{Rebind}]{\rebind} \hat{X}_q,
\end{equation}
where $\unbind$ denotes the unbinding transformation and $\rebind$ its inverse, i.e. rebinding.

\subsection{Invertible Component Mapping}

We first formalize the mapping used to project holistic  visual features into components in the fine-grained latent space.

\begin{theorem}
Given a skew-symmetric matrix $A$, the Cayley transform \cite{cayley}
\begin{equation}
Q = (I - A)(I + A)^{-1}
\label{eq:cayley}
\end{equation}
yields an orthogonal matrix $Q$.
\label{theorem}
\end{theorem}

\noindent $Q$ provides a bijective mapping between visual and latent spaces, enabling conversion between holistic representations and fine-grained components without additional losses.

\noindent \textbf{Component Unbinding} \quad
Given an image representation $X_r \in \mathbb{R}^D$, the Invertible Component Mapper (ICM) first decomposes it into $N$ chunks $\{X_r^i\}_{i=1}^N$, each of dimensionality $d$ such that $D = N \cdot d$. 
A learnable matrix $A_0^i \in \mathbb{R}^{d \times d}$ is used for each chunk to construct a skew-symmetric matrix
\begin{equation}
A^i = A_0^i - (A_0^i)^\top,
\end{equation}
and the corresponding $Q^i$ is obtained via \cref{eq:cayley}. Then we compute the components $Z_r$ with
\begin{equation}
Z_r^i = X_r^i Q^i,\quad Z_r = \unbind (X_r) = \{Z_r^i\}_{i = 1} ^ N.
\end{equation}
Thanks to the orthogonality of $Q^i$, this mapping can be easily inverted. Given edited components $\hat{Z}_q = \{\hat{Z}_q^i\}_{i=1}^N$, the corresponding holistic representation can be reconstructed as
\begin{equation}
\hat{X}_q = \rebind(\hat{Z}_q)=\operatorname{Concat}_{i=1}^N\Big[ \hat{Z}_q^i (Q^i)^\top\Big].
\label{eq:rebind}
\end{equation}
This ensures that components can be mapped back to holistic representations unchanged.

\subsection{Adaptive Component Editing}
Naturally, during a modification process, some components (\textbf{active}) are edited while others (\textbf{preserved}) are unchanged. However, this is usually not specified explicitly in the user input $T_m$. Therefore, we infer active and preserved components by comparing the reference $Z_r$ with the target $Z_t$.

\noindent \textbf{POT-Guided Matching} \quad
Components may be removed or added during modification, so regular Optimal Transport is ill-suited for CIR. We resort to Partial OT (POT) to model these dynamics. 
We define the pairwise cost matrix $C$ as
\begin{equation}
C_{ij} = 1 - \cos(Z_r^i, Z_t^j).
\end{equation}
POT computes a transport plan $\pi \in \mathbb{R}_+^{N \times N}$ that matches only a fraction $\rho \in [0,1]$ of the total mass, with $\pi_{ij}$ denoting the mass transported from the $i$-th reference component to the $j$-th target component:
\begin{equation}
\begin{aligned}
\pi^\star &= \arg\min_{\pi \ge 0} \langle \pi, C \rangle_F - \varepsilon H(\pi), \\
\text{s.t. }&\ \pi \mathbf{1}_N \le p, \\
&\ \mathbf{1}_N^\top \pi \le q^\top, \\
&\ \mathbf{1}_N^\top \pi \mathbf{1}_N = \rho,
\end{aligned}
\label{eq:pot}
\end{equation}
where $H(\pi) = - \sum_{i,j} \pi_{ij} \log \pi_{ij}$ is the entropy term, $\langle \cdot, \cdot \rangle_F$ denotes the Frobenius dot-product, $\mathbf{1}_N$ denotes an $N$-dimensional all-one vector, $p$ and $q$ are uniform marginals over $N$ components.
We solve \cref{eq:pot} using the Sinkhorn algorithm \cite{sinkhorn} with gradient tracking disabled. As shown in \cref{fig:pipeline}(b), the resulting plan $\pi^\star$ estimates how likely a component of an image is to be preserved:
\begin{equation}
a_i^\star = N \cdot \sum_{j=1}^N \pi^\star_{ij}, \quad
t_j^\star = N \cdot \sum_{i=1}^N \pi^\star_{ij}.
\label{eq:astar}
\end{equation}

\noindent \textbf{Adaptive Component Editor} \quad
Given reference components $Z_r = \{Z_r^i\}_{i=1}^N$ and modification text embedding $F_m$, a lightweight mask predictor first attends each component to $F_m$ via cross-attention and predicts a preserving probability $a_i \in (0, 1)$ from the resulting feature interactions.
This predicted mask is supervised by the POT-derived soft labels $a^\star$ using the binary cross-entropy loss:
\begin{equation}
\mathcal{L}_{\text{bce}} = -\mathbb{E}_i \Big[ a_i^\star \log a_i + (1\! -\! a_i^\star)\! \log (1\!-\!a_i) \Big].
\end{equation}

Finally, the edited components $\hat{Z}_q$ are obtained by selectively modifying the active ones while preserving the others:
\begin{equation}
\hat{Z}_q^i = a_i \odot Z_r^i +  \operatorname{Edit}\Big [(1-a_i) \odot Z_r^i, F_m \Big ],
\end{equation}
where $\odot$ is the Hadamard product and $\operatorname{Edit}[\cdot]$ denotes the modifying process, implemented with cross-attention following previous studies \cite{tme, qure}.

\subsection{Rebinding for Holistic Retrieval}

\noindent \textbf{Component Rebinding} \quad
Given the predicted mask $a$ and the POT-derived target mask $t^\star$ for reference and target images, respectively, we define active and preserved components $\hat{Z}_r^a, Z_r^p$ for the reference, and $Z_t^a, Z_t^p$ for the target as follows:

\begin{equation}
\begin{aligned}
Z_r^p &= a \odot Z_r, \\
\hat{Z}_r^a &= \operatorname{Edit}\Big [(1-a) \odot Z_r, F_m \Big ], \\
Z_t^p &= t^\star \odot Z_t, \\
Z_t^a &= (1-t^\star) \odot Z_t.
\end{aligned}
\end{equation}

Following prior work \cite{tme}, we use the robust contrastive loss over a batch of size $B$:
\begin{align}
S_{ij} &= \frac{\operatorname{exp}((\hat{X}_q^i)^\top X_t^j)}
{\sum_{k=1}^B \operatorname{exp}((\hat{X}_q^i)^\top X_t^k)}, \\
\ell(\hat{X}_q, X_t) &=\!\! - \frac{1}{\sum_i y_i}\!\! \sum_{i=1,j \ne i}^B \!\!\!\!y_i \log (1\! -\! S_{ij}),
\end{align}
where $\hat{X}_q$ and $X_t$ are query and target rebound to the visual space, and $y_i$ is a pseudo-label indicating cleanliness of triplets, fitted by a Gaussian Mixture Model. We define the main retrieval loss as:
\begin{equation}
\mathcal{L}_{\text{main}} = \ell\big[\rebind(Z_r^p + \hat{Z}_r^a), \rebind(Z_t^p+Z_t^a) \big],
\label{eq:main-loss}
\end{equation}
where $\rebind$ is the rebinding transform in \cref{eq:rebind}.

\noindent \textbf{Semantic Consistency Loss} \quad
Intuitively, preserved components correspond to semantic information shared between reference and target (see \cref{fig:pipeline}(c) for an illustration). This component-level consistency is enforced in the rebound visual space by swapping them before rebinding. We define the Semantic Consistency Loss as:
\begin{equation}
\mathcal{L}_{\text{sc}} = 
\ell\Big[\rebind(Z_r^p\! +\! Z_t^a), \rebind(Z_t^p\!+\!\hat{Z}_r^a) \Big].
\end{equation}

\noindent \textbf{Training Objective} \quad
The aggregated total loss for our proposed \modelname{} is defined as:
\begin{equation}
\mathcal{L} = \mathcal{L}_{\text{main}} + \lambda_{\text{bce}} \mathcal{L}_{\text{bce}} + \lambda_{\text{sc}}\mathcal{L}_{\text{sc}},
\end{equation}
where $\lambda_{\text{bce}}$ and $\lambda_{\text{sc}}$ are hyper-parameters.

\begin{table*}[t]
\centering
\setlength{\tabcolsep}{2pt}
\begin{tabular}{l c c c c c c c c c}
\toprule
\multirow{2}{*}{Model} & \multicolumn{2}{c}{Dress} & \multicolumn{2}{c}{Shirt} & \multicolumn{2}{c}{Top \& Tee} & \multicolumn{3}{c}{Average} \\
\cmidrule(lr){2-3} \cmidrule(lr){4-5} \cmidrule(lr){6-7} \cmidrule(lr){8-10}
& R@10 & R@50 & R@10 & R@50 & R@10 & R@50 & R@10 & R@50 & Avg. \\
\midrule
 ComqueryFormer \cite{comqueryformer}&28.85  &55.38  &25.64  &50.22  &33.61  &60.48  &29.37  &55.36  & 42.37 \\
 CompoDiff \cite{compodiff}          &38.39  &51.03  &41.68  &56.02  &45.70  &57.32  &41.92  &54.79  &48.36\\
 SSN \cite{ssn}                      & 34.36 & 60.78 & 38.13 & 61.83 & 44.26 & 69.05 & 38.92 & 63.89 & 51.41 \\
 CLIP4CIR \cite{clip4cir}            & 37.67&63.16 &39.87&60.84 &44.88 &68.59 &40.81 &64.20&52.51 \\
 SADN \cite{sadn}                    & 40.01 & 65.10 & 43.67 & 66.05 & 48.04 & 70.93 & 43.91 & 67.36 & 55.64 \\
CoPE \cite{cope}& 39.85 & 66.98 & 45.03 & 66.81 & 48.61 & 72.01 & 44.50 & 68.60 & 56.55 \\
CASE \cite{case}                     & 47.44 & 69.36 & 48.48 & 70.23 & 50.18 & 72.24 & 48.70 & 70.61 & 59.66 \\
 TG-CIR \cite{tgcir}                 & 45.22 & 69.66 & 52.60 & 72.52 & 56.14 & 77.10 & 51.32 & 73.09 &62.21 \\
 QuRe \cite{qure}& 46.80 & 69.81 & 53.53 & 72.87 & 57.47 & 77.77 & 52.60 & 73.48 & 63.04 \\
HUG \cite{hug} &48.37	&71.56	&51.62&	74.41&	58.26&	78.22&	52.75&	74.73	&63.74 \\
TME \cite{tme}& 49.73  &71.69  & 56.43  & 74.44  & 59.31  & 78.94  & 55.16  & 75.02  & 65.09  \\
\midrule
\textbf{\modelname{} (Ours)}&  \textbf{50.98}\std{0.33}&	\textbf{72.14}\std{0.21}&	\textbf{56.79}\std{0.23}&	\textbf{74.45}\std{0.11}&\textbf{59.59}\std{0.19}&	\textbf{79.01}\std{0.13}&	\textbf{55.79}\std{0.12}&	\textbf{75.20}\std{0.09}	&\textbf{65.49}\std{0.08}\\
\bottomrule
\end{tabular}
\caption{Comparison with state-of-the-arts on Fashion-IQ. Results are reported as mean\std{std}. Best scores are marked in \textbf{bold}.}
\label{tab:fiq-sota}
\end{table*}

\section{Experiments}
\label{sec:experiment}

\subsection{Experimental Setup}

\noindent \textbf{Datasets and Metrics} \quad
We evaluate our proposed \modelname{} on two mainstream Composed Image Retrieval benchmarks. \textbf{(i)} \textbf{Fashion-IQ} \cite{fashioniq}. It serves as a key fashion-oriented benchmark, comprising 18,000 training triplets and 6,016 validation triplets (spanning 15,536 candidate images). 
\textbf{(ii)} \textbf{CIRR} \cite{cirr}. This benchmark comprises 36,554 triplets constructed from 21,552 real-world images.
Retrieval performance is assessed using the standard Recall@K metric across two datasets. For CIRR, we also utilize the $\text{Recall}_{\text{subset}}$@K metric provided by it, which challenges the model to retrieve the target within a hard-negative set.

\noindent \textbf{Implementation Details} \quad
Following prior work \cite{tme, hug}, we adopt BLIP-2 \cite{blip2} as our backbone. Our model is implemented in PyTorch and trained with the AdamW 
optimizer 
using a batch size of 128. All experiments are conducted on a single A100-40G GPU. 

\subsection{Comparison with State-of-the-arts}
We conduct comprehensive comparisons on both Fashion-IQ and CIRR. As shown in \cref{tab:fiq-sota} and \cref{tab:cirr-sota}, our proposed \modelname{} achieves the best overall performance and competitive results across metrics. These results demonstrate the effectiveness of our Unbind--Edit--Rebind approach in capturing fine-grained modifications at the component level while maintaining holistic visual consistency.
\begin{figure}[th]
    \centering
    \includegraphics[width=\linewidth]{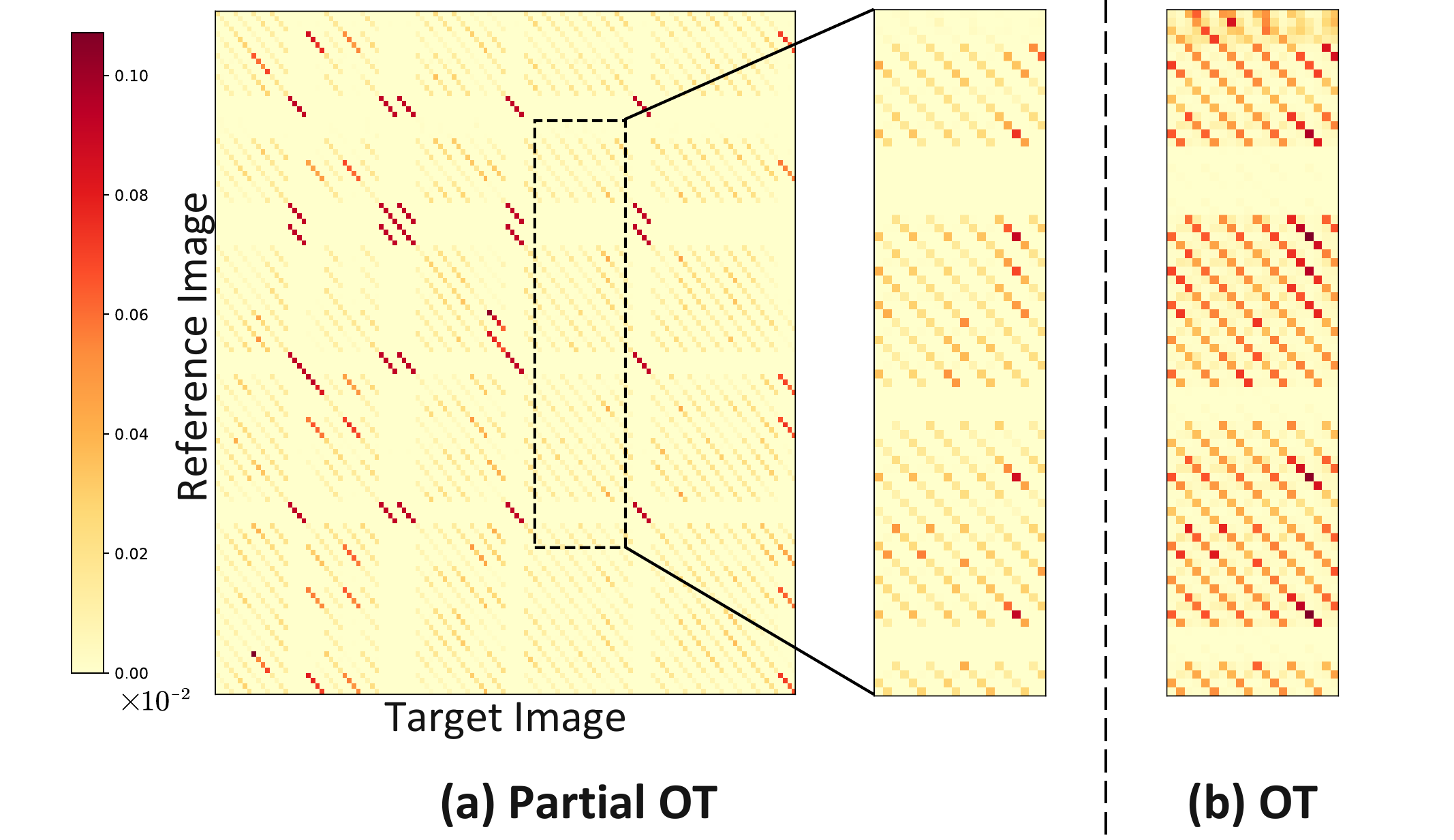} 
    \caption{Computed transport plan of our POT and standard OT. POT avoids incorrect component matches present in OT, enabling precise editing.}
    \vspace{-0.5em}
    \label{fig:pot}
\end{figure}
\begin{figure}[t]
    \centering
    \includegraphics[width=\linewidth]{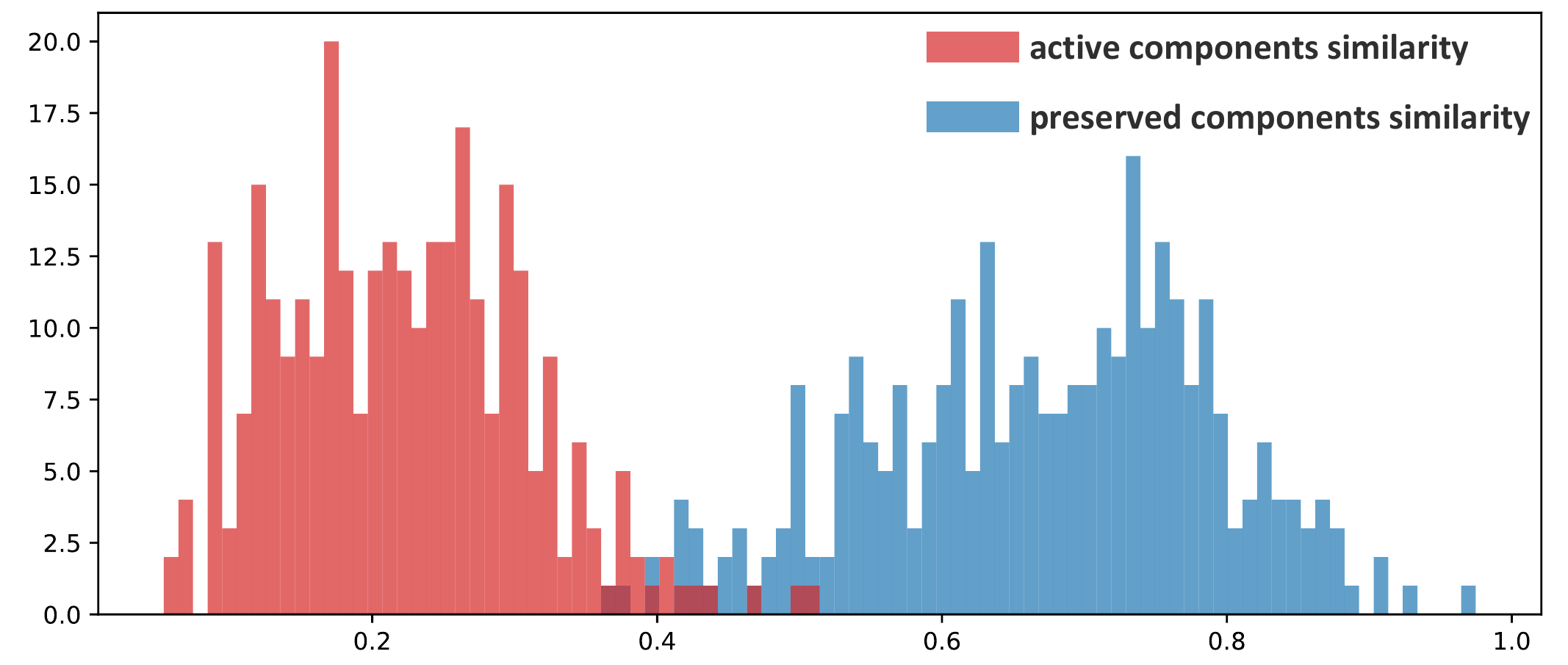} 
    \caption{
    Similarity of reference and target components.
    Preserved components are more similar to their target counterparts than active ones.
    }
    \label{fig:bar}
    \vspace{-0.5em}
\end{figure}
\subsection{Ablation Studies}
\noindent \textbf{Component Mapping} \quad
Our proposed Invertible Component Mapper is key to the Unbind-Edit-Rebind pipeline. We conduct ablation studies to demonstrate its necessity and effectiveness, showing that either removing or replacing it degrades component-level editing and retrieval performance.
\begin{table*}[t]
\setlength{\tabcolsep}{2pt}
\centering
\begin{tabular}{l c c c c c c c c}
\toprule
\multirow{2}{*}{Model} & \multicolumn{4}{c}{Recall@K} & \multicolumn{3}{c}{Recall\textsubscript{subset}@K} & \multirow{2}{*}{(R@5+R\textsubscript{s}@1)/2} \\
\cmidrule(lr){2-5} \cmidrule(lr){6-8}
& K=1 & K=5 & K=10 & K=50 & K=1 & K=2 & K=3 & \\
\midrule
ComqueryFormer \cite{comqueryformer}  &25.76 &61.76 &75.90 &95.13 &51.86 &76.26 &89.25 & 56.81\\
CompoDiff \cite{compodiff}  &32.39 &57.61 &77.25 &94.61 &67.88 &85.29 &94.07 & 62.75\\
CLIP4CIR \cite{clip4cir}    &42.05 &76.13 &86.51 &97.49 &70.15 &87.18 &94.40 &73.14 \\
SSN \cite{ssn}              & 43.91& 77.25& 86.48& 97.45& 71.76& 88.63& 95.54& 74.51\\
TG-CIR \cite{tgcir}         & 45.25& 78.29& 87.16& 97.30& 72.84& 89.25& 95.13& 75.57\\
CoPE \cite{cope}            & 49.18& 80.65& 89.86& 98.05& 72.34& 88.65& 95.30& 76.50\\
ENCODER \cite{encoder}              & 46.10& 77.98& 87.16& 97.64& 76.92& 90.41& 95.95& 77.45\\
CASE \cite{case}            & 48.00&79.11 &87.25 &97.57 &75.88 &90.58 &96.00 & 77.50\\
QuRe \cite{qure}            & 52.22& 82.53& 90.31& 98.17 & 78.51& 91.28& 96.48& 80.52\\
SPRC \cite{sprc}            & 51.96	&82.12&	89.74&	97.69	&80.65&	92.31	&96.60&	81.39\\
Air-Know \cite{airknow}&51.97&	82.25&	90.42&	\textbf{98.25}&	79.21	&91.94	&96.87&	80.73\\
INTENT \cite{intent}&53.37&	83.16&	90.73&	98.22&	80.24&	92.37&	96.89	&81.70\\
HUG \cite{hug}& 51.09&	83.20&	\textbf{92.03}	&97.89	&80.65	&91.80	&95.93	&81.93\\
TME \cite{tme}&53.42&	82.99&	90.24	&98.15	&81.04	&92.58	&96.94	&82.02\\
\midrule
\textbf{\modelname{} (Ours)} &\textbf{53.86}\std{0.18}&	\textbf{83.87}\std{0.12}&	91.08\std{0.11}&	98.01\std{0.04}&	\textbf{81.20}\std{0.07}&	\textbf{92.68}\std{0.14}&	\textbf{97.65}\std{0.05}&	\textbf{82.54}\std{0.08}\\
\bottomrule
\end{tabular}
\caption{Comparison with state-of-the-arts on CIRR. Results are reported as mean\std{std}. Best scores are marked in \textbf{bold}.}
\vspace{0.5em}
\label{tab:cirr-sota}
\centering
    \setlength{\tabcolsep}{6pt}
\begin{tabular}{c l c c c c c c c c c}
\toprule
\multirow{2}{*}{ID} & \multirow{2}{*}{Variant} & \multicolumn{2}{c}{Dress} & \multicolumn{2}{c}{Shirt} & \multicolumn{2}{c}{Top \& Tee} & \multicolumn{3}{c}{Average} \\
\cmidrule(lr){3-4} \cmidrule(lr){5-6} \cmidrule(lr){7-8} \cmidrule(lr){9-11}
& & R@10 & R@50 & R@10 & R@50 & R@10 & R@50 & R@10 & R@50 & Avg. \\
\midrule
(1) & \textbf{\modelname{} (Ours)}&  \textbf{50.98}&	\textbf{72.14}&	\textbf{56.79}&	\textbf{74.45}&\textbf{59.59}&	\textbf{79.01}&	\textbf{55.79}&	\textbf{75.20}&\textbf{65.49}\\
\midrule
\multicolumn{11}{l}{\scalebox{1.0}{\textit{Invertible Component Mapping}}} \\
(2) & \textit{w/o} ICM &48.79&	70.75&	54.17&	73.60&	58.08	&78.48	&53.68&	74.28&	63.98 \\
(3) & \textit{w/o} Rebind& 48.04& 70.90&	54.56&	73.31&	57.52&	78.99	&53.37&	74.40&	63.89 \\
(4) & \textit{w/\hphantom{o}} Linear &48.79	&70.71&	54.51	&74.04&	58.24&	78.79 &53.85& 74.51&	64.18\\
\midrule
\multicolumn{11}{l}{\scalebox{1.0}{\textit{POT-Guided Component Matching}}} \\
(5) & \textit{w/\hphantom{o}} Regular OT &48.59	&71.24&	54.81&	73.75&	57.83&	78.68&	53.74	&74.56	&64.15\\
(6) & \textit{w/\hphantom{o}} Bipartite Matching &43.78&	67.13&	48.82&	69.58&	52.42&	74.35&	48.34&	70.35&	59.35\\
(7) & \textit{w/\hphantom{o}} Pairwise Similarity &42.24&	66.73	&47.89&	67.91&	50.43	&72.92&	46.85	&69.19	&58.02\\
\midrule
\multicolumn{11}{l}{\scalebox{1.0}{\textit{Adaptive Component Editing}}} \\
(8) & \textit{w/o} $\mathcal{L}_{\text{bce}}$ &48.69&	70.50&	54.56&	73.75&	57.93	&78.74	&53.73&	74.33	&64.03\\
(9) & \textit{w/\hphantom{o}} Full Interaction &47.94&	70.85	&54.86&	72.87	&56.91	&78.74	&53.24&	74.15&	63.70
 \\
(10) & \textit{w/o} $\mathcal{L}_{\text{sc}}$ & 48.04	&70.55&	54.27	&73.11&	57.42	&78.07&	53.24&	73.91&	63.58
\\
(11) & \textit{w/\hphantom{o}} Component-level $\mathcal{L}_{\text{sc}}$ &48.49	&70.90&	53.83&	73.16	&57.52	&78.58&	53.28&	74.21&	63.75
 \\
\bottomrule
\end{tabular}
\caption{Ablation studies on Fashion-IQ. Results are averaged over three runs. Best scores are marked in \textbf{bold}.}
\label{tab:ablation}
\vspace{-1.0em}
\end{table*}

In \cref{tab:ablation}, we first compare \modelname{} with common CIR patterns with holistic and component-level alignment. Variant (2) and Variant (3) correspond to retrieval solely in the holistic and component spaces, respectively. Both variants show performance drops compared to \modelname{}, demonstrating the effectiveness of our proposed Unbind-Edit-Rebind pipeline.
Furthermore, we compare our mapping using Cayley transform with a simple linear mapping in Variant (4). This leads to a performance drop, demonstrating that, unlike the na\"ive alternative, our invertible Cayley transform preserves the structure necessary for effective component editing, while requiring no additional losses to maintain its orthogonality.
\begin{figure*}[t]
    \centering
    \includegraphics[width=\linewidth]{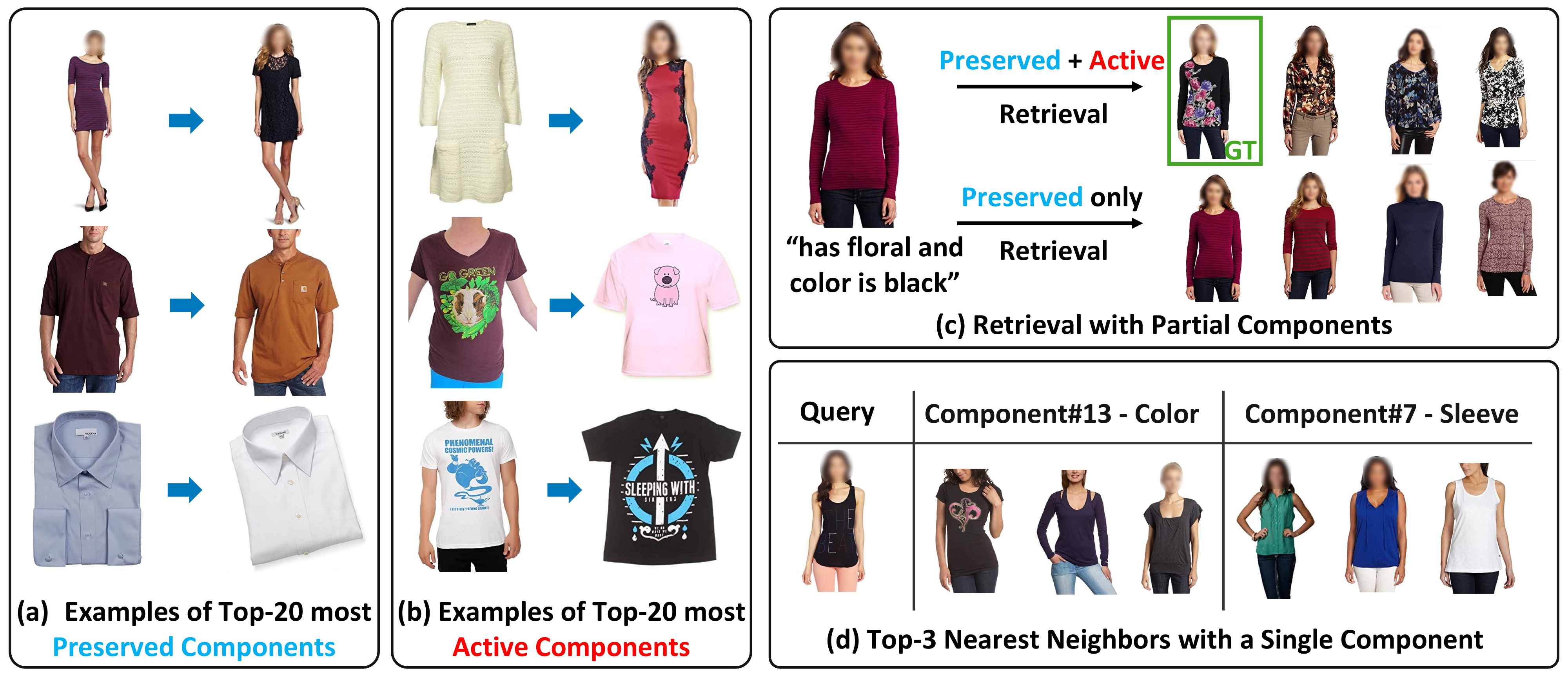}
    \caption{
        Qualitative analysis illustrating the effect of component space in our model. (a) Images with more preserved components tend to be similar after modification. (b) More active components can mean more intensive modifications. (c) Retrieval with only preserved components results in similar images, while retrieval with full information finds GT. (d) k-NN of a single component shows that they capture disentangled semantics.
    }
    \vspace{-0.5em}
    \label{fig:case}
\end{figure*}

\noindent \textbf{Effect of POT} \quad
In \cref{tab:ablation}, Variants (5-7) compare the proposed POT-Guided Component Matching with common matching methods. 
POT shows a performance gain compared to Variant (5) with regular OT for modeling addition and removal of components. 
Comparison with Variant (6) shows that component-level correspondence in our \modelname{} is not simply a one-to-one matching but a flexible dynamic process which may involve multiple components at the same time. 
Variant (7) serves as a baseline, supporting our claim that computing similarity directly is suboptimal for retrieval.

\noindent \textbf{Adaptive Component Editing} \quad
We evaluate the effect of adaptive editing using Variant (8), which removes $\mathcal{L}_{\text{bce}}$, and Variant (9), which treats all components as active ones. Both variants lead to performance drops, demonstrating the effect of adaptive editing on fine-grained components.
With Variants (10) and (11), we also verify that: 
(i) Use of adaptive editing in the modifying process is beneficial; 
(ii) Alignment in the holistic space is better than alignment in the component space for modeling this process, which is consistent with observations from Variants (2) and (3).

\subsection{Model Analysis}
\noindent \textbf{OT Plan Visualization} \quad
We visualize the computed transport plan in \cref{fig:pot}. Our observations are as follows: 
(i) Different from a simple pairwise similarity matrix, the OT plan does not consist of a single diagonal from the top-left to bottom-right, demonstrating the flexibility of OT; 
(ii) Multiple large transport masses can appear in the same row or column, unlike bipartite matching which produces a hard one-to-one matching; 
(iii) In the region corresponding to unmatched components, Partial OT assigns lower transport mass compared to OT, reducing incorrect assignments.
These observations justify the use of POT over other choices.

\noindent \textbf{Components Partitioning} \quad
We analyze the component similarity distributions in \cref{fig:bar}. 
The blue and red bars denote the similarity distributions of preserved and active components, respectively. 
As shown in the figure, preserved components consistently exhibit higher similarity than active ones. 
This observation aligns with the intended role of the two component groups,
indicating that \modelname{} effectively separates visual information from components that need to be edited.

\noindent \textbf{Distinguishing Components} \quad
We verify that the model distinguishes preserved and active components according to the user's intention by inspecting the internal states of \modelname{}. 
In \cref{fig:case} (a) and (b), we show examples from the Fashion-IQ dataset of (reference, target) pairs with most preserved and active components. Images with most preserved components tend to be similar in shape, color, or state. In contrast, image pairs with more active components tend to have more intensive changes in their overall appearance. This demonstrates that our proposed \modelname{} adaptively modulates its representations based on the reference image and the requested modification, rather than relying on a fixed set of preserved components, which would lack flexibility.

\begin{figure}[t]
\centering
\captionsetup[subfigure]{labelformat=empty}
\subcaptionbox{$\lambda_{\text{bce}}$}
    {\includegraphics[width=0.23\textwidth]{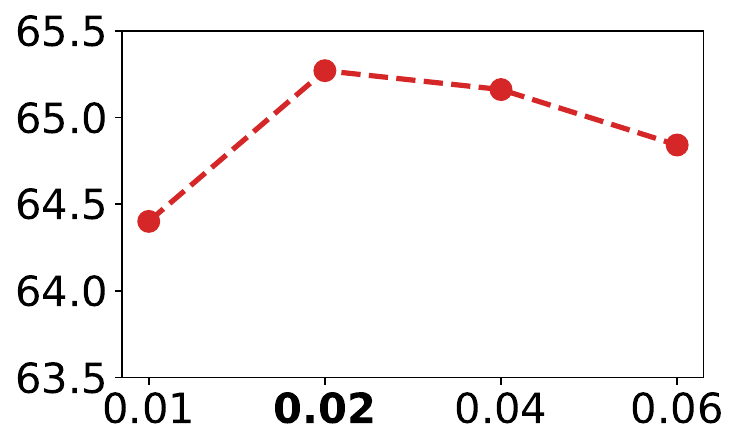}}
\subcaptionbox{$\lambda_{\text{sc}}$}
    {\includegraphics[width=0.23\textwidth]{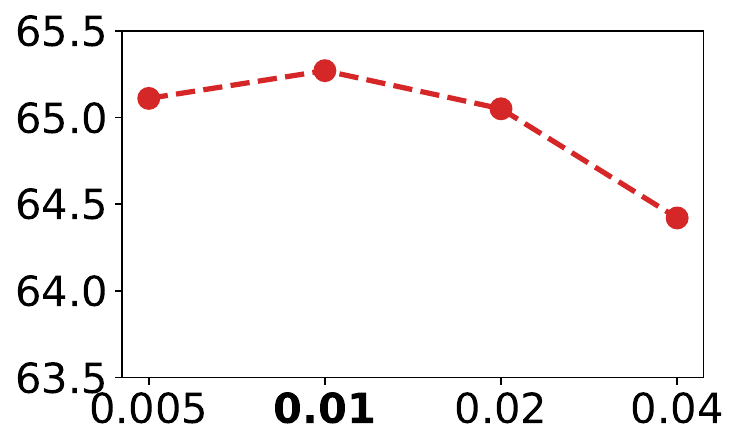}}

\subcaptionbox{Transport mass $\rho$}
    {\includegraphics[width=0.23\textwidth]{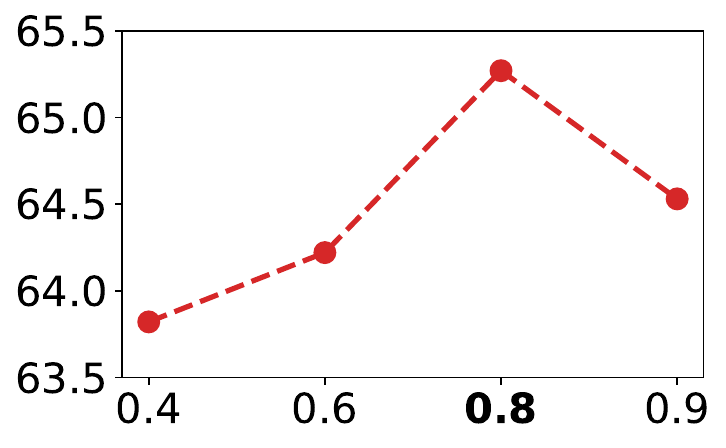}}
\subcaptionbox{\#Comp. per image $N$}
    {\includegraphics[width=0.23\textwidth]{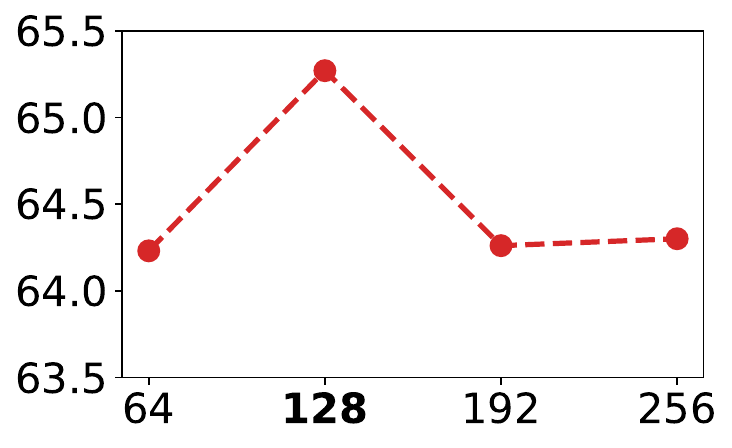}}

\caption{Hyper-parameter sensitivity on the Fashion-IQ dataset.
Metric: average recall over three categories.}
\label{fig:hyperparam}
\vspace{-1.0em}
\end{figure}
\noindent \textbf{Retrieval with Partial Components} \quad
We further validate that \modelname{} correctly distinguishes between active and preserved components by performing retrieval with only subsets of components. 
As shown in \cref{fig:case} (c), when retrieving with preserved components alone, the top-4 retrieved images consistently maintain the reference's unchanged properties, such as color, shape, or overall style. This demonstrates that the model effectively identifies which components should remain invariant during the modification process. 
Overall, these results further verify that \modelname{} flexibly handles queries, ensuring that both preservation and modification are reflected in corresponding retrieval outcomes.

\noindent \textbf{Component-level Semantics} \quad
To examine whether the learned components capture meaningful visual factors, we perform component-wise nearest-neighbor retrieval. Given a query image, we use only one component as the query representation and rank candidate images according to their similarity in the same component. As shown in \cref{fig:case} (d), the neighbors retrieved by Component \#13 share similar color characteristics with the query, while those retrieved by Component \#7 exhibit a sleeveless design. Meanwhile, the retrieved images vary in other aspects, such as garment shape and style. These examples support the components' role as fine-grained representations for adaptive editing.

\noindent \textbf{Hyper-parameter Sensitivity} \quad
Hyper-parameters include: (i) $\lambda_{\text{bce}}$ balancing the binary cross-entropy loss, (ii) $\lambda_{\text{sc}}$ balancing the Semantic Consistency Loss, (iii) $\rho$ controlling the maximum transported mass for POT-Guided Matching, and (iv) $N$ specifying the number of components from each holistic visual representation of a single image.
As shown in \cref{fig:hyperparam}, our \modelname{} is fairly stable to loss coefficients $\lambda_{\text{bce}}$ and $\lambda_{\text{sc}}$.
For the Partial OT transport mass $\rho$, a restrictive mass budget may leave preserved components unmatched, whereas an excessive budget may introduce noisy correspondences. 
A similar trade-off is for the number of components $N$: excessively fine decomposition may fragment semantics, while overly coarse decomposition limits the granularity.

\begin{table}[t]
    \centering
    \resizebox{\linewidth}{!}{%
        \begin{tabular}{lccccc}
            \toprule
            \textbf{Model}
            & \makecell{\textbf{Training}\\\textbf{Memory (GB)}}
            & \makecell{\textbf{Training Time}\\\textbf{per Epoch (s)}}
            & \makecell{\textbf{Inference}\\\textbf{Memory (GB)}}
            & \makecell{\textbf{Inference Time}\\\textbf{ per Query(ms)}} \\
            \midrule
            TME & 23.39  & 100.80 &8.08 &2.49 \\
            Ours & 23.31  & 110.84 &6.97 &2.56 \\
            Ours \textit{w/o} POT & 22.15 & 99.87 & 6.97 & 2.57 \\
            \bottomrule
        \end{tabular}%
    }
    \caption{Efficiency comparison on the CIRR dataset. Results are averaged over 10 measured epochs.}
    \label{tab:efficiency}
    \vspace{-1.0em}
\end{table}

\noindent \textbf{Training and Inference Efficiency} \quad
As shown in \cref{tab:efficiency}, our method exhibits training and inference efficiency comparable to the previous baseline.
The proposed POT module introduces only about 10 seconds of additional training time with negligible memory overhead. Moreover, POT is training-only, thus introducing no extra inference cost.

\section{Conclusion}
\label{sec:conclusion}
In this work, we present \modelname{}, an Unbind--Edit--Rebind framework for Composed Image Retrieval.
Our method disentangles holistic visual representations into fine-grained components, selectively edits relevant components according to the modification intent, and rebinds the edited components for retrieval in the holistic space, leveraging a bijective mapping with Cayley transform and Partial Optimal Transport to ensure precise and flexible fine-grained level editing. 
Extensive comparisons show that \modelname{} outperforms prior methods.
We provide a novel mechanism for bridging the gap between component-level modifications and holistic image semantics, which we hope will inspire future research.

\section{Acknowledgments}
We sincerely thank the anonymous reviewers and chairs for their efforts and constructive suggestions, which have greatly helped us improve the manuscript. 
This work is supported in part by the National Natural Science Foundation of China under grants 62606126, 624B2088 and 62571298. 

\bibliography{aaai2027}
\end{document}